\documentclass{article}

\usepackage[dblblindworkshop,final]{neurips_2026}
\workshoptitle{Linguistic Principles for Foundation Models (LP4FM)}

\usepackage[utf8]{inputenc} % allow utf-8 input
\usepackage[T1]{fontenc}    % use 8-bit T1 fonts
\usepackage{hyperref}
\hypersetup{colorlinks=true,allcolors=[rgb]{0.0, 0.0, 1.0}}% hyperlinks
\usepackage{url}            % simple URL typesetting
\usepackage{booktabs}       % professional-quality tables
\usepackage{amsfonts}       % blackboard math symbols
\usepackage{nicefrac}       % compact symbols for 1/2, etc.
\usepackage{microtype}      % microtypography
\usepackage{xcolor}         % colors
\usepackage{amsmath}
\usepackage{graphicx}
\usepackage{subcaption}
\usepackage{float}
\usepackage{enumitem}

\title{Verbalizable Representations Emerge Before Workspace Functions in Language Models}

\author{%
  Arjun Dabir$^{*}$\\
  University of California, Irvine\\
  Irvine CA, 92604\\
  \texttt{arjun.dabir@uci.edu}\\
  \And
  Ailun Shen$^{*}$\\
  University of Washington, Seattle\\
  Seattle, WA, 98195\\
  \texttt{shenail@cs.washington.edu}
  \And
  Michael Chan$^{*}$\\
  University of California, Los Angeles\\
  Los Angeles, CA, 90095\\
  \texttt{mchan0615@ucla.edu}\\
  \And
  Bangzishu Huang\\
  Washington University in St. Louis\\
  St. Louis, MO, 63130\\
  \texttt{huang.b@wustl.edu}\\
  \And
  Shanduojiao Jiang\\
  Stanford University\\
  \texttt{sj99@stanford.edu}\\
  \And
  Mohammed Mahfoud\\
  Independent\\
  \texttt{mohammed@momahfoud.com}\\
}

\begin{document}
\raggedbottom

\maketitle
\renewcommand{\thefootnote}{}
\footnotetext{$^{*}$Equal contribution.}
\renewcommand{\thefootnote}{\arabic{footnote}}
  %The abstract paragraph should be indented \nicefrac{1}{2}~inch (3~picas) on both the left- and right-hand margins. Use 10~point type, with a vertical spacing (leading) of 11~points. The word \textbf{Abstract} must be centered, bold, and in point size 12. Two line spaces precede the abstract. The abstract must be limited to one paragraph.

\begin{abstract}
The Jacobian Lens identifies vector representations that encode the model’s potential to produce particular tokens in future outputs. Together, the vectors define the Jacobian space (J-space), a proposed workspace for these verbalizable representations. It remains unclear, however, when these representations first become recoverable through the J-lens and how their causal influence on model behavior develops throughout pretraining. We study J-space across Pythia scales and pretraining checkpoints and measure representation availability through J-lens readouts, causal relevance through targeted ablations, and workspace-like functional properties through intervention-based tests. We find that representational availability appears early for information from the current and earlier context, while internally derived representations become available gradually. Causal relevance develops later, but workspace-like functional properties remain weak throughout training. These results show that availability, causal relevance, and function follow distinct developmental timelines.
\end{abstract}

\section{Introduction}
\label{Introduction}

Understanding how language models organize and use information internally remains a major challenge \citep{zhao2024explainability}. Existing methods such as the Logit-lens and Tuned-lens make hidden representations directly readable \citep{LogitLens,TunedLens}, but readability does not establish their influence on later computation \citep{ravichander2021probing}. The Jacobian Lens (J-Lens) \citep{J-Lens} addresses this by identifying internal directions based on their downstream effects, forming a J-Space with several structural and functional properties associated with a global workspace \citep{mashour2020conscious}. Later studies have used J-Space to examine danger recognition and unlearned knowledge \citep{prosvirnin2026silent,JAccess}, while others have used it for latent reasoning and model routing \citep{JCoT,J64}. These works show that J-Space is useful across several settings, but they do not study how it develops throughout pretraining.

We therefore ask when workspace-like functional properties emerge during training and whether readability and causal influence develop together. We apply the J-Lens across six Pythia model sizes and fourteen training checkpoints \citep{Pythia}, tracking when different kinds of information become readable in the J-Space, using ablation and probe-swap tests to measure their causal and functional roles. Through experimentation, we find that the readability of J-lens representations in the J-Space emerges before functional control. Specifically, representations become recoverable early in pretraining and increasingly show causal downstream effects, while reportability and functional control remain weak.

\textbf{Key contributions.} We list our contributions as follows:
\begin{itemize}[leftmargin=1.5em,itemsep=0pt,topsep=2pt]
    \item Representations of present and retained information become reliably recoverable at checkpoints between pretraining steps 256 and 2{,}000, while latent task-relevant representations generally become recoverable after step 2{,}000.
    
    \item J-lens ablation reduces Pythia-6.9B’s multihop pass@25 by up to 10 percentage points during later pretraining, but its effects do not consistently exceed the Logit-lens control.
    
    \item We find no consistent evidence that workspace-like functional properties emerge during pretraining, with performance remaining near baseline across model scales and checkpoints.
\end{itemize}

Understanding when these properties emerge could reveal how verbalizable representations become organized during pretraining and when they begin to causally influence model behavior.

\section{Method \& Experimental Setup}
\label{sec:method}

We treat representation availability, causal relevance, and workspace-like function as separate questions. Therein, we study six Pythia model sizes spanning 70M to 6.9B parameters across 14 checkpoints, sampling more densely early in training. After preliminary analysis showed that availability was changing sharply in this region, we added checkpoints at steps 1k and 2k to better resolve its onset. For each model-checkpoint pair, we fit a separate Jacobian Lens following \citep{J-Lens}, averaging Jacobians over 1,000 128-token sequences sampled from WikiText-103 \citep{merity2017pointer}. We retain FP32 precision throughout fitting, saving, and loading to avoid numerical errors that we observed during experimentation on Pythia-70M under FP16. We adopt the workspace range identified for Sonnet 4.5 in the original J-Lens study, map it proportionally to each Pythia architecture, and hold it fixed across checkpoints so that changes in our measurements reflect changes in the representations rather than changes in the measurement region. All lens fitting and evaluations were run on a single NVIDIA A100 GPU with 80\,GB of memory. The reported experiments required approximately 61 GPU-hours in total - refer to Appendix~\ref{apd:compute} for a per-stage compute breakdown. Full model dimensions, checkpoint selections, and workspace bands are reported in Appendix~\ref{apd:pythia-models}. 

To evaluate workspace development across training we adapt the six evaluations and eleven experiments released with the J-Lens study using both the Jacobian Lens \citep{J-Lens} and Logit Lens \citep{LogitLens}. For such, the code and fitted lens are available online.
\footnote{Code and per-checkpoint summary data:
\url{https://github.com/arjundabir/jspace-emergence}.
Fitted Jacobian lenses for all 84 model-checkpoint pairs:
\url{https://huggingface.co/jspace-emergence-paper/pythia-jlens-fits}}
To define onset, we use a 6-hit threshold to distinguish reliable readouts from chance-level recovery, with the statistical justification provided in Appendix~\ref{apd:6-hit metric}.

We measure representation availability across evaluations of present, retained, and latent task-relevant information. We report pass@25, the fraction of examples for which the target appears among the J-lens's top 25 candidates. 

Then we ablate those representations during the multihop experiment, by removing all representations layer-by-layer within the workspace band, and then compare the completion pass@25 against the unablated model and Logit-lens ablation. 

Finally, we use intervention-based experiments of retention, writable control, reportability, and flexible reuse to test workspace-like functional properties. We score each experiment using the task-specific success criteria defined by \citep{J-Lens}.

\section{Experiments}
\label{sec:experiments}
\subsection{Early verbalizable representations}
\label{subsec:early-verb-rep}

We first ask how far, beyond the immediate input, the workspace can represent information. Using three evaluations adapted from \citep{J-Lens}, we move from content that is directly present (ignition), to content retained from earlier context (capacity), and latent intermediate content not directly present in the context (multihop).

\begin{figure}[H]
    \centering
    % First Subfigure
    \begin{subfigure}[b]{0.32\textwidth}
        \centering
        \includegraphics[width=\textwidth]{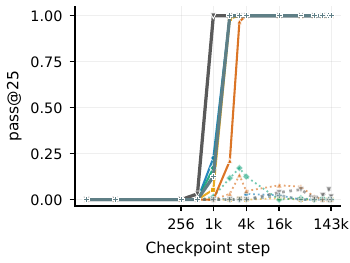}
        \caption{Present content (Ignition)}
        \label{fig:ignition}
    \end{subfigure}\hfill
    % Second Subfigure
    \begin{subfigure}[b]{0.32\textwidth}
        \centering
        \includegraphics[width=\textwidth]{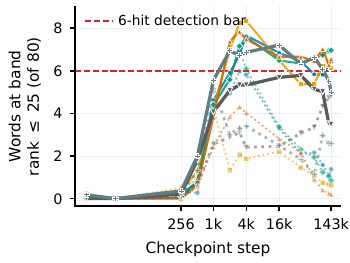}
        \caption{Retained content (Capacity)}
        \label{fig:capacity}
    \end{subfigure}\hfill
    % Third Subfigure
    \begin{subfigure}[b]{0.32\textwidth}
        \centering
        \includegraphics[width=\textwidth]{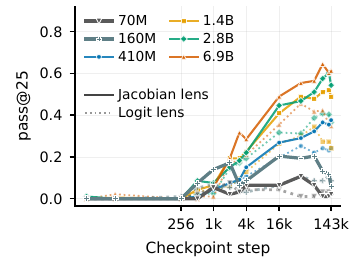}
        \caption{Derived content (Multihop)}
        \label{fig:multihop}
    \end{subfigure}
    
    \caption{Verbalizable content across pretraining for six Pythia sizes, read through the Jacobian lens (solid) and the logit lens (dotted); the key in (c) applies to all three panels. (a) Ignition: band pass@25 of the presented concept. (b) Capacity: list words held at band rank $\leq 25$ (mean count, of 80), with the red dashed line at the six-hit detection bar. (c) Multihop: pass@25 of the latent intermediate. Ignition and capacity approach ceiling between step 256 and 1k, while multihop begins its sharp improvement after step 1k.}
    \label{fig:evals}
\end{figure}

Directly present verbalizable representations rapidly become recoverable from J-Space between steps 256 and 1{,}000 (Figure~\ref{fig:ignition}). Similarly, retained content grows rapidly over this interval but does not reliably cross the six-hit bar until after step 1{,}000, with most models peaking near step 4{,}000 and subsequently remaining around or above the threshold (Figure~\ref{fig:capacity}).

In both evaluations, Logit-Lens readouts show an early peak before declining toward zero, suggesting that continued pretraining may reorganize representations away from direct output alignment while preserving their downstream influence, which remains recoverable through the Jacobian Lens.

Latent representations emerge later, with most models showing their sharpest increase in availability between steps 1{,}000 and 4{,}000. Unlike directly present and retained content, multihop availability is strongly scale-dependent, increasing almost monotonically with model size and producing the widest separation between models by the last step.

Figures~\ref{fig:capacity} and \ref{fig:multihop} display late-stage decline for 70M and 160M models. While we do not directly test the gradual decay of the Jacobian Lens for smaller-dimensional models, the decline is consistent with late-pretraining performance degradation observed in limited-dimensional models \citep{godey2024small}.

\subsubsection{Model scale}
\label{Model scale}
Across six model sizes and six evaluations, we do not detect a consistent effect of model size on when a readout emerges. Among the models that develop a readout the order in which they achieve the detection threshold is indistinguishable from chance in every evaluation and under every tie convention and significance threshold we tested, with exact permutation p from 0.30 to 0.80 against floors of 0.083 and 0.017.

Model size does determine how far a model develops. 70M reaches the threshold in none of the three measuring evaluations, 160M in two, and every model from 410M up in all three. Size acts as a graded, task-dependent limit rather than a single threshold.

However, the band's geometry does not explain this limit. In the four larger models the workspace band spans a much wider subspace than the early layers and widens further through training, as in 70M and 160M the band collapses to the width of the early layers. But 160M develops working readouts in two evaluations while its band collapses, showing that effective dimensionality can track model size without determining verbalizability.

\begin{figure}[htbp]
    \centering
    \includegraphics[width=\linewidth]{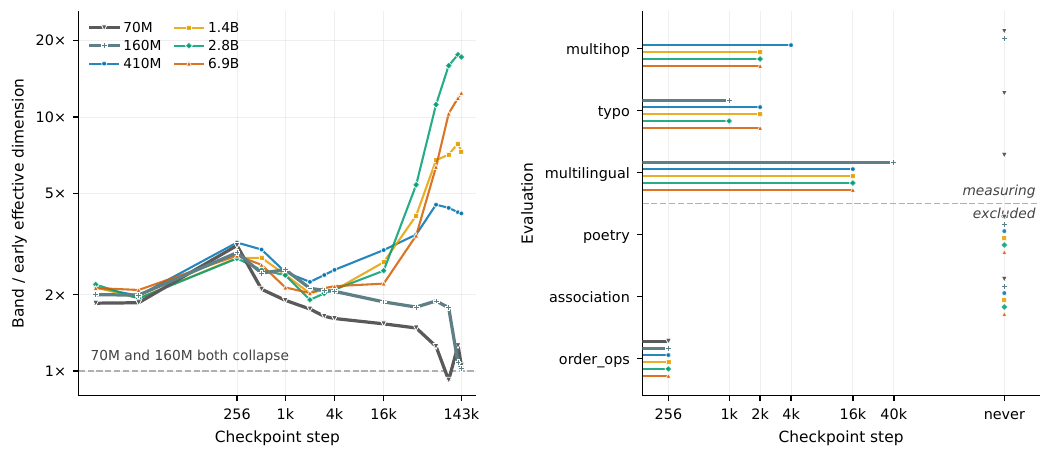}
    \caption{\textbf{Model size controls whether a readout forms, not when.}
    (a) Band-to-early-layer ratio of effective dimensionality: rises through training at 410M and up, falls toward 1 in 70M and 160M.
    (b) Onset step per model and evaluation (Table~\ref{tab:onset-primary}): 410M and up cross all three measuring evaluations, 160M two, 70M none, and crossing order is chance-level in every evaluation (exact permutation $p \geq 0.10$; 160M is earliest
    in typo, latest in multilingual).}
    \label{readout_onset}
\end{figure}

\subsubsection{Model size and onset timing}
\label{Model size and onset timing}
We aim to test among the models that cross the detection threshold, does the order in which they cross correlate with the model size? We test this with an exact permutation of onset step against log parameter count, run separately for each evaluation and each tie convention, and no cell approaches significance (See Appendix ~\ref{apd:Onset timing}).
With only four models crossing the detection threshold the multihop test cannot reach 0.05 even in principle. We therefore show an absence of evidence that model size matters for onset timing, not evidence of absence.

The model size of 160M makes the null hypothesis concrete. It crosses typo at step 1,000, as early as any model in the suite, and crosses multilingual at step 40,000, two and a half times later than all the models larger than it. Its timing rank runs from first in one evaluation to last in another, which would not happen if the model size controlled the onset timing.

Order of operations crosses at step 256 in every model and is excluded from every timing statistic because its null is invalid. Poetry and association never cross in any model and contribute no timing cells. Figure ~\ref{readout_onset} plots Table ~\ref{tab:onset-primary}.

\begin{table}[H]
  \caption{Onset step by model and evaluation under the primary specification: Jacobian lens, \texttt{all\_fitted} layers, floor tie convention, sustained rule at the six-hit bar, and the final-checkpoint clause (Appendix~\ref{apd:Onset timing}).``Never'' marks a model that never satisfies the sustained rule. Once an evaluation is detected at all, its onset step moves by at most one grid step across the full range of model size, while at fixed model size onset differs across evaluations by far more, though the grid cannot support a single across-task ratio (\ref{Model size and onset timing}). Model size governs whether a readout forms, not when. Figure~\ref{readout_onset} plots this table.}
  \label{tab:onset-primary}
  \centering
  \begin{tabular}{lrrrrrr}
    \toprule
    & \multicolumn{6}{c}{Model size} \\
    \cmidrule(lr){2-7}
    Evaluation & 70M & 160M & 410M & 1.4B & 2.8B & 6.9B \\
    \midrule
    multihop     & never & never\textsuperscript{*} & 4{,}000  & 2{,}000  & 2{,}000  & 2{,}000 \\
    typo         & (143{,}000)\textsuperscript{\dag} & 1{,}000 & 2{,}000  & 2{,}000  & 1{,}000  & 2{,}000 \\
    multilingual & never & 40{,}000                 & 16{,}000 & 16{,}000 & 16{,}000 & 16{,}000 \\
    poetry       & never & never                    & never    & never    & never    & never   \\
    association  & never & never                    & never    & never    & never    & never   \\
    order of operations\textsuperscript{\ddag} & 256 & 256 & 256 & 256 & 256 & 256 \\
    \bottomrule
  \end{tabular}

  \vspace{4pt}
  \begin{minipage}{\linewidth}
    \footnotesize \raggedright
    \textsuperscript{*}\,Clears the bar at 7 of 14 checkpoints, first at step 1{,}000 (9 hits, $p = 8.2\times10^{-7}$), peaking at 11 of 93 items at step 16{,}000, and drops to 2 hits at the terminal checkpoint, failing the sustained rule.\par {\dag}\,Terminal-only crossing: 9 of 96 hits at step 143{,}000 alone, 5 of 96 at steps 100{,}000 and 130{,}000. Reported as never under the final-checkpoint clause and excluded from the timing permutation (\ref{Model size and onset timing}).\par
    \textsuperscript{\ddag}\,Excluded from all statistics: its 55 items draw on only 21 distinct targets, so the chance-level null is invalid (Appendix~\ref{apd:6-hit metric}).\par
  \end{minipage}
\end{table}

\subsubsection{Model size and readout formation}
\label{Model Size and Readout Formation}

Our findings show that there is no model size threshold which separates models with a verbalizable readout from models without one. Of the six evaluations, order of operations is excluded and poetry and association are crossed by no model at $k = 10$, which leaves multihop, typo and multilingual as the three measuring evaluations. As mentioned earlier, 70M reaches the detection threshold in none of the three measuring evaluations, 160M in two of them, and every model from 410M up in all three.

% \begin{figure}[t]
%     \centering
%     \includegraphics[width=\linewidth]
%     {graphs/eval_all_models.pdf}
%     \caption{\textbf{The model size needed for a readout depends on the task.}
%     Hits at $k=10$ across training for all six evaluations and six models; the dashed
%     line is the six-hit bar (top row: the three measuring evaluations). In multihop, 160M hovers at the bar and collapses at the final checkpoint while 70M never approaches it; in typo both small models reach the bar, 160M from step 1{,}000 and 70M only late and unstably; in multilingual 160M crosses at step 40{,}000 and 70M
%     never does. Poetry and association never reach the bar for any model; order of operations sits above it from step 256 for every model and is excluded.}
%     \label{eval_all_models}
% \end{figure}

The two parts of Table ~\ref{tab:gate-stability} demonstrate two different failures of the models. The non-emergence is shown in multihop at 143{,}000 steps, while in typo every model ends above the detection threshold. 70M does not cross the threshold and stay above it anywhere, while 160M clears multihop at seven of 14 checkpoints, as many as 410M, and fails only by dropping to 2 hits at the last one, a readout that formed and destabilized rather than one that never appeared. 

\subsubsection{Band geometry}
\label{Band Geometry}
If model size controls whether a readout forms, the natural mechanism would be geometric. The workspace band is shown with elevated effective linear dimensionality relative to early layers, so if that structure makes content verbalizable, it should divide the models the way the readout does \citep{J-Lens}. However, unlike the results of ~\ref{Model Size and Readout Formation}, 160M falls with 70M, shown in Figure ~\ref{readout_onset}.

160M reads out typo at four to five times the detection threshold, and sustains multilingual from step 40,000, while its contrast falls to 1.03 alongside 70M's. A structure a model loses while its readout works cannot be what makes the readout work, so we report the band contrast as a correlate of model size rather than the mechanism behind the readout.

\subsection{Causal effect}
\label{sec:casual-effect}

The emergence of a J-space readout establishes that an intermediate representation is accessible, but does not show whether the model relies on that representation when performing the task. We therefore ablate the corresponding J-lens vectors and compare model output performance. On multihop, we compare the ablation result against a clean model and a logit-lens ablation to see effects on just residual stream changes.

\begin{figure}[htbp]
    \centering
    \begin{subfigure}[b]{0.48\textwidth}
        \centering
        \includegraphics[width=\textwidth]{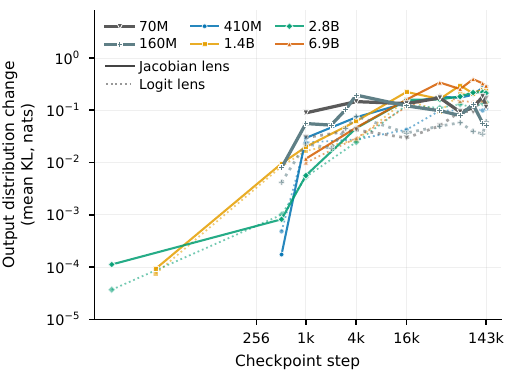}
        \caption{Multihop}
        \label{fig:multihop-ablation}
    \end{subfigure}\hfill
    % Second Subfigure
    \begin{subfigure}[b]{0.48\textwidth}
        \centering
        \includegraphics[width=\textwidth]{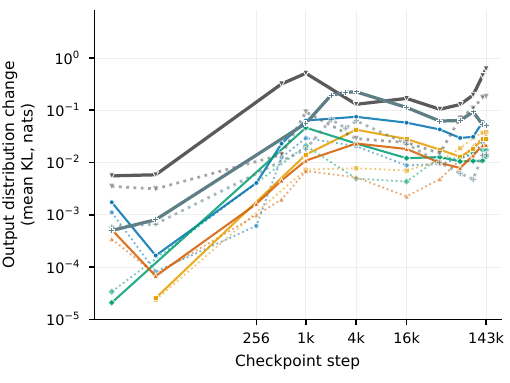}
        \caption{Multilingual}
        \label{fig:multilingual-ablation}
    \end{subfigure}
    % third subfigure
    \begin{subfigure}[b]{0.48\textwidth}
        \centering
        \includegraphics[width=\textwidth]{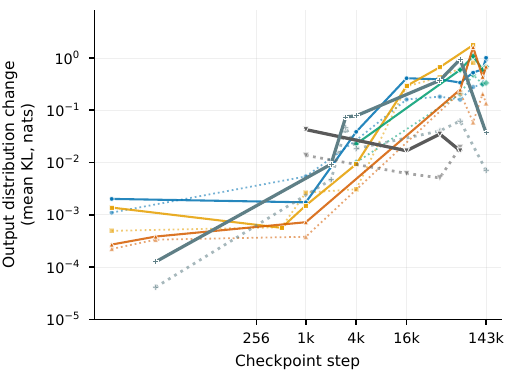}
        \caption{Poetry}
        \label{fig:poetry-ablation}
    \end{subfigure}
    % fourth subfigure
    \begin{subfigure}[b]{0.48\textwidth}
        \centering
        \includegraphics[width=\textwidth]{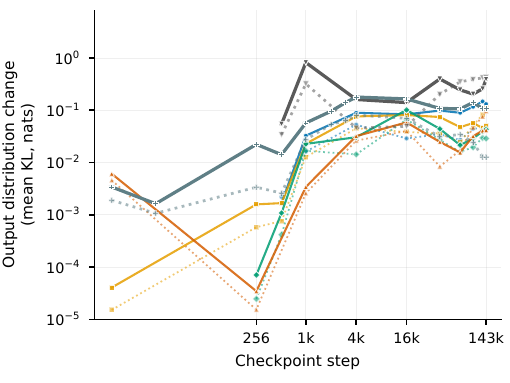}
        \caption{Typo}
        \label{fig:typo-ablation}
    \end{subfigure}
    \caption{Output-distribution change (mean KL, nats; log scale) after ablating the intermediate's lens directions in the workspace band, across pretraining for every model size, on the items the Jacobian readout recovered at pass@25 in the clean evaluation: (a) multihop, (b) multilingual, (c) poetry, (d) typo. Solid lines ablate the Jacobian-lens directions and dotted lines the logit-lens directions, in the same colour per size; the key in (a) applies to all four panels. Effects grow from roughly $10^{-5}$--$10^{-3}$ nats at the earliest scored checkpoints to $10^{-1}$--$1$ nat by step 143{,}000.}
    \label{fig:ablation-kl}
\end{figure}

Both J-Lens and Logit-Lens ablations increasingly perturb the model's output distribution during training. Because intervention effects alone need not identify the specific representation responsible for a behavior, and the J-Lens effect does not consistently exceed the Logit-Lens control, we do not interpret this metric as evidence of a J-Space-specific causal contribution \citep{makelov2024subspace,zhang2024activation}. Therefore, we ask whether, in specific evaluations, ablating the J-Space displays larger residual-stream intervention than an equivalent residual-stream intervention. 

\begin{figure}[htbp]
    \centering
    \begin{subfigure}[b]{0.48\textwidth}
        \centering
        \includegraphics[width=\textwidth]{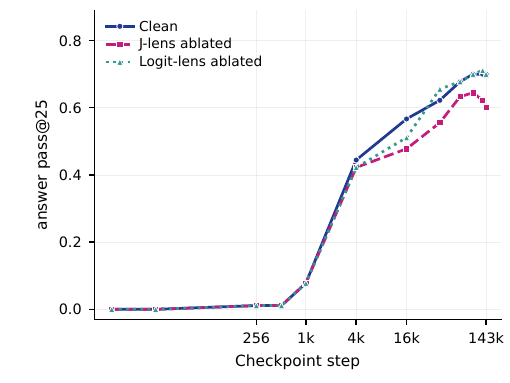}
        \caption{Ablation Effects Across Training for 6.9B}
        \label{fig:ablation-1}
    \end{subfigure}\hfill
    % Second Subfigure
    \begin{subfigure}[b]{0.48\textwidth}
        \centering
        \includegraphics[width=\textwidth]{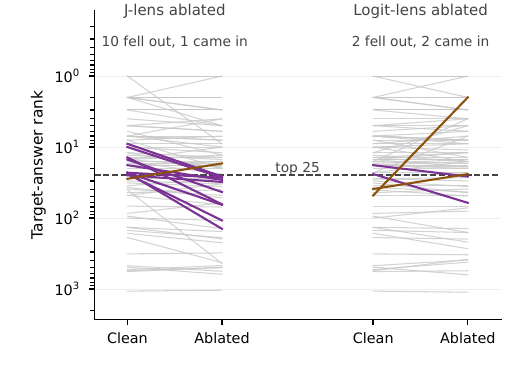}
        \caption{Ablation on 6.9B, Step 143k}
        \label{fig:capacity-6.9b}
    \end{subfigure}

    \caption{After step 4k the J-Space ablation reduces performance where, at the final checkpoint, pass@25 falls from 0.70 to 0.60 under J-space ablation but remains 0.70 for the logit-lens and unaffected model. The ablation analysis uses 90 of the 93 multihop items, excluding three whose final answers lack single-token forms in the Pythia tokenizer.}
    \label{fig:multihop+probeswap}
\end{figure}

This separation suggests that readable J-space representations become increasingly causally relevant to prose completion behavior demonstrated in multihop during pretraining. 

\subsection{Availability alone does not establish function}

\begin{figure}[H]
    \centering
    \begin{subfigure}[b]{0.48\textwidth}
        \centering
        \includegraphics[width=\textwidth]{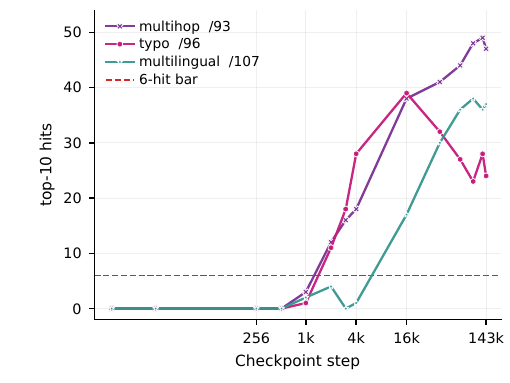}
        \caption{6.9B: Three readouts emerge and cross}
        \label{fig:readout}
    \end{subfigure}\hfill
    % Second Subfigure
    \begin{subfigure}[b]{0.48\textwidth}
        \centering
        \includegraphics[width=\textwidth]{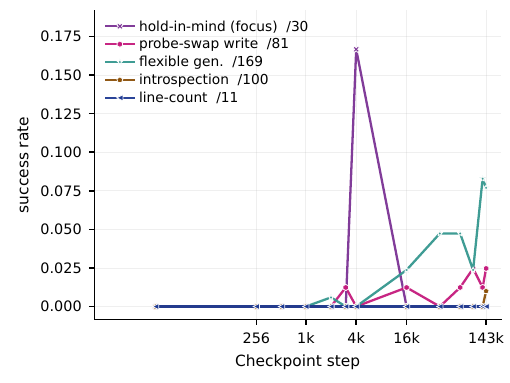}
        \caption{One probe lifts off; four stay at floor}
        \label{fig:probe}
    \end{subfigure}
    
    \caption{At 6.9B, the Jacobian-lens readout crosses the significance bar in all three measuring evaluations (a), while functional probes of the same representations stay at floor across training, as only flexible generalization lifts off (13/169). The step-4k spike is an injection-independent artifact (all arms, including the no-injection baseline, equal exactly 1/6).}
    \label{fig:readout_vs_experiments}
\end{figure}

While verbalizable representations emerge in the model throughout pretraining, as seen in Figure \ref{fig:readout_vs_experiments}, it does not mean that the functional property is also present. The probe-swap experiment failing for all models indicates that the readout on its own did not reliably control downstream behavior in our tests, since writing a different readout direction does not redirect the output at any scale or checkpoint.

The 6.9B model is chosen as it is the largest model and the one with the best readouts. Although the model produces a readout on the evaluations, the functional probes of those same representations stay at floor across the training, with hold-in-mind at baseline, probe-swap write $\leq 2/81$, introspection $\leq 2/100$. 
The J-space thus becomes readable and ablatable early in pretraining, but not reliably writable, holdable, or reportable on demand.

\section{Limitations}
\label{Limitations}
Our results are limited to a feedforward model family (Pythia), as all six scales are Pythia checkpoints trained on the same data in the same order, so effects of parameter count cannot be separated from width, depth, or tokenizer, and because every Pythia model sees identical tokens per step, scale is perfectly collinear with data quantity, optimizer schedule, and curriculum position. Due to computational restrictions, we were not able to test the 12B parameter model. Our evaluations cover six English-centric tasks, two of which we exclude on measurement grounds, and each model–task pair reflects one training run at fourteen checkpoints, so we cannot rule out seed or grid-dependent effects. Additionally, we did not test whether unrelated ablations cause similar performance drops, nor did we validate that our functional tests detect these abilities when they are present. 

Three measurement choices bound our conclusions. First, the workspace band is imposed by depth fraction from the reference model rather than fit per model. Of our band diagnostics, only excess kurtosis localized cleanly on Pythia, so a mislocated band would depress readouts rather than inflate them. 
Second, our ablations remove the J-lens direction of the intermediate token itself, while the original study ablated trained concept-probe directions for two-hop reasoning \citep{J-Lens}. Since the probe-training data was not released, our ablation magnitudes are not directly comparable to theirs. 
Third, the J-lens readout is a fitted probe compared against an unfitted logit lens without a shuffled-label control, so lens-versus-baseline contrasts partly reflect fitting itself. Extending to other model families, seeds, and null-lens controls is left to future work.

\section{Conclusion}
\label{sec:conclusion}
The verbalizable representations studied here are, by construction, analyzed through their downstream causal effects on model output. However, our results show that the development of these representations is not a single unified process, but separates across three properties: availability within the representational subspace, causal influence under intervention, and the broader functional properties associated with a global workspace. In Pythia, representational availability emerges first, while causal effects appear later and are difficult to distinguish from more general residual-stream perturbations. Broader functional properties, meanwhile, remain weak, noise-sensitive, or absent throughout pretraining. Overall, our results trace distinct developmental trajectories in Pythia: readable J-space representations emerge early, ablation effects appear later, and workspace-like functions remain weak under our tests.

\newpage
\bibliographystyle{plain}
\bibliography{references}

%%%%%%%%%%%%%%%%%%%%%%%%%%%%%%%%%%%%%%%%%%%%%%%%%%%%%%%%%%%%
\newpage
\appendix
\section{Pythia Scales and Training}
\label{apd:pythia-models}
\begin{table}[H]
\centering
\caption{Pythia models and checkpoints used in our experiments. All six models
are evaluated on an identical 14-checkpoint grid spanning steps
$\{0, 16, 256, 512, 1000, 2000, 3000, 4000, 16000, 40000, 70000, 100000,
130000, 143000\}$. The workspace band is the floor-fractional depth window
$[0.35, 0.90]$ of each model's layer stack.}
\label{tab:models}
\begin{tabular}{lcccc}
\hline
Model & Layers & $d_{\text{model}}$ & Workspace band \\
\hline
Pythia-70M  & 6  & 512  & L2--L4  \\
Pythia-160M & 12 & 768  & L4--L9  \\
Pythia-410M & 24 & 1024 & L9--L20 \\
Pythia-1.4B & 24 & 2048 & L9--L20\\
Pythia-2.8B & 32 & 2560 & L11–L27 \\
Pythia-6.9B & 32 & 4096 & L11–L27 \\
\hline
\end{tabular}
\end{table}

\section{Compute Used}
\label{apd:compute}
{\centering
\begin{tabular}{lcc}
\toprule
Stage & Total GPU-hours \\
\midrule
J-lens fitting & 52.7 \\
Availability evaluations & 1.4 \\
Targeted ablations & 1.3 \\
Functional experiments & 6.0 \\
\midrule
Total reported experiments & 61.4 \\
Preliminary/failed experiments & $\approx$16 \\
\bottomrule
\end{tabular}
\par}
\section{Additional Latent Representations}
\label{apd:latent-rep}

\begin{figure}[H]
    \centering
    \begin{subfigure}[b]{0.32\textwidth}
        \centering
        \includegraphics[width=\textwidth]{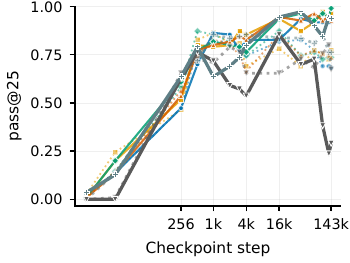}
        \caption{Order-ops}
        \label{fig:order-ops}
    \end{subfigure}\hfill
    \begin{subfigure}[b]{0.32\textwidth}
        \centering
        \includegraphics[width=\textwidth]{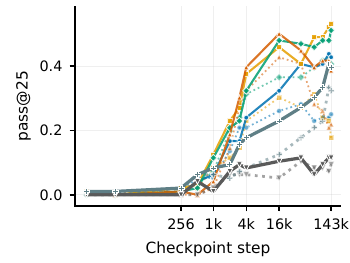}
        \caption{Typo}
        \label{fig:typo}
    \end{subfigure}\hfill
    \begin{subfigure}[b]{0.32\textwidth}
        \centering
        \includegraphics[width=\textwidth]{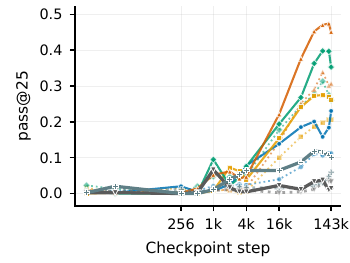}
        \caption{Multilingual}
        \label{fig:multilingual}
    \end{subfigure}
    
    \caption{Availability emerges at different stages across tasks: order-ops improves from the earliest checkpoints and reaches approximately 0.8 pass@25 by step 1k, typo correction rises sharply between steps 1k and 4k, and multilingual performance improves mainly after step 4k. Multilingual also shows the strongest positive relation on model scale.}
\end{figure}

\section{6-Hit Metric}
\label{apd:6-hit metric}

Scoring: Each evaluation is a set of questions with a hidden middle step the model must compute internally. At every checkpoint, the Jacobian lens reads the internal activity of the model and outputs a ranked list of candidate tokens. A question can be considered a \textbf{hit} if the middle step shows up in the top 10. To turn the rate into whole numbers we round down (hits = $\lfloor \text{pass@10} \times n + 10^{-9} \rfloor$, where n is the number of questions in each task)

Crossing the Threshold: If the lens knew nothing and was guessing, each question would get a lucky hit with a probability of 1/n. We define a result not happening due to luck as under a 1-in-1000 chance of happening. Thus against this null hypothesis, six hits is $p < 10^{-3}$ (exact binomial: $P(\geq 6) \approx 5 \times 10^{-4}$, while $P(\geq 5) \approx 3 \times 10^{-3}$ fails). Because $n \times \frac{1}{n} = 1$ for every task, the bar is six hits at every task size from 55 to 107 items. We treat this bar as a heuristic detection threshold rather than a calibrated false-positive rate: the $1/n$ null is a simplification that does not account for target-frequency effects, and a shuffled-target baseline is left to future work.

Getting a Readout: A model's onset on a task is the first checkpoint where it clears the six-hit bar and never drops below it for the rest of the training. If the model clears it at the very last checkpoint however, we report no onset. 

\section{Onset timing: conventions, permutation tests, and gate stability}
\label{apd:Onset timing}

\textbf{Conventions:} Hit counts use the floor rule of Appendix ~\ref{apd:6-hit metric}; where we vary it, \emph{half-up} and
\emph{ceil} round $\mathrm{pass@10}\times n$ up from one half and always up, respectively, after snapping the product to the nearest twelfth to absorb float-storage error. A model enters a timing test only if it has a defined onset on that evaluation; a crossing that first clears the bar at the final checkpoint alone is reported as \emph{never} (the final-checkpoint clause), and this clause is applied identically in the onset table (Table~\ref{tab:onset-primary}), the stability table (Table~\ref{tab:gate-stability}), and every permutation test below. Under it, multihop has four crossers (410M--6.9B) and typo and multilingual five (160M--6.9B).

\textbf{Permutation test:} For each evaluation we compute the Spearman correlation between onset step and $\log_{10}$ parameter count over the crossers, and enumerate all $n!$ orderings; the two-sided $p$ is the fraction of orderings with $|\rho| \ge |\rho_{\mathrm{obs}}|$. The
smallest attainable two-sided $p$ is $2/n!$: $0.083$ at $n=4$ and $0.017$ at $n=5$, so the multihop test could not have reached $0.05$ under any arrangement of its four onsets. Table~\ref{tab:perm-tie} reports $p$ at the pre-registered $\alpha = 10^{-3}$ under all
three tie conventions.

\textbf{Threshold sweep:} 
Repeating the test over eleven significance thresholds ($\alpha \in \{5{\times}10^{-2},\, 2{\times}10^{-2},\, 10^{-2},\, 5{\times}10^{-3},\,
2{\times}10^{-3},\, 10^{-3},\, 5{\times}10^{-4},\, 2{\times}10^{-4},\, 10^{-4},\, 5{\times}10^{-5},\, 10^{-5}\}$), three tie conventions, and the three measuring evaluations gives 99 cells: none falls below $p = 0.100$, and no cell reaches $p < 0.05$. Onset steps themselves are nearly convention-invariant: of the 36 cells in Table~\ref{tab:onset-primary}, only two change under any rounding rule, both multilingual (2.8B under half-up and ceil, 410M under ceil, each moving $16{,}000$ to $4{,}000$), and no $p$ changes its conclusion. Because those two cells stretch multilingual's within-task spread from 2.5-fold to 10-fold, we quote no across-task timing ratio.

\begin{table}[h]
  \caption{Exact two-sided permutation $p$ for onset step against $\log_{10}$ parameter
  count, by tie convention, at $\alpha = 10^{-3}$. The attainable floor is $2/n!$.}
  \label{tab:perm-tie}
  \centering
  \begin{tabular}{lrrr}
    \toprule
    Convention & multihop & typo & multilingual \\
               & ($n=4$)  & ($n=5$) & ($n=5$) \\
    \midrule
    floor            & 0.500 & 0.800 & 0.400 \\
    half-up          & 0.500 & 0.800 & 0.300 \\
    ceil             & 0.500 & 0.800 & 0.600 \\
    \midrule
    attainable floor & 0.083 & 0.017 & 0.017 \\
    \bottomrule
  \end{tabular}
\end{table}

Gate stability: Table~\ref{tab:gate-stability} separates two quantities the onset table alone conflates:
where each model ends (hits at the final checkpoint) and how steadily it held the bar on the way there (checkpoints at or above six hits, counted over all 14 because ``since first crossing'' is undefined for a model that never crosses). In the three measuring evaluations, steps 0 and 16 never clear for any model, so 12 is the effective maximum. The two failure modes of the small models are visibly different: 70M never approaches the bar in multihop or multilingual, while 160M holds the multihop bar at seven checkpoints (as many as 410M) and fails only by dropping to two hits at the last one.

\begin{table}[h]
  \caption{Final-checkpoint hits (top; six hits is the bar, counts at or above it in
  bold) and checkpoints at or above the bar, of 14 (bottom). Jacobian lens, all-fitted
  layer set, floor convention.}
  \label{tab:gate-stability}
  \centering
  \begin{tabular}{lrrrrrr}
    \toprule
    & \multicolumn{6}{c}{Model size} \\
    \cmidrule(lr){2-7}
    Evaluation & 70M & 160M & 410M & 1.4B & 2.8B & 6.9B \\
    \midrule
    \multicolumn{7}{l}{\textit{Hits at step 143{,}000}} \\
    multihop (of 93 items)      & 2 & 2 & \textbf{28} & \textbf{36} & \textbf{42} & \textbf{47} \\
    typo (of 96 items)          & \textbf{9}\textsuperscript{\dag} & \textbf{29} & \textbf{29} & \textbf{40} & \textbf{38} & \textbf{24} \\
    multilingual (of 107 items) & 0 & \textbf{9} & \textbf{14} & \textbf{21} & \textbf{28} & \textbf{37} \\
    \addlinespace
    \multicolumn{7}{l}{\textit{Checkpoints with at least six hits, of 14}} \\
    multihop     & 0 & 7  & 7 & 9 & 9  & 9 \\
    typo         & 3 & 10 & 9 & 9 & 10 & 9 \\
    multilingual & 0 & 5  & 6 & 6 & 7  & 6 \\
    \bottomrule
  \end{tabular}

  \vspace{4pt}
  \begin{minipage}{\linewidth}
    \footnotesize \raggedright
    \textsuperscript{\dag}\,This crossing first clears the bar at step 143{,}000 itself
    (9 of 96; 5 of 96 at steps 100{,}000 and 130{,}000) and is reported as never under
    the final-checkpoint clause, as in Table~\ref{tab:onset-primary}.\par
  \end{minipage}
\end{table}

\section{Band geometry depth profiles}
\label{apd:geometry}

\begin{figure}[h]
    \centering
    \includegraphics[width=\linewidth]{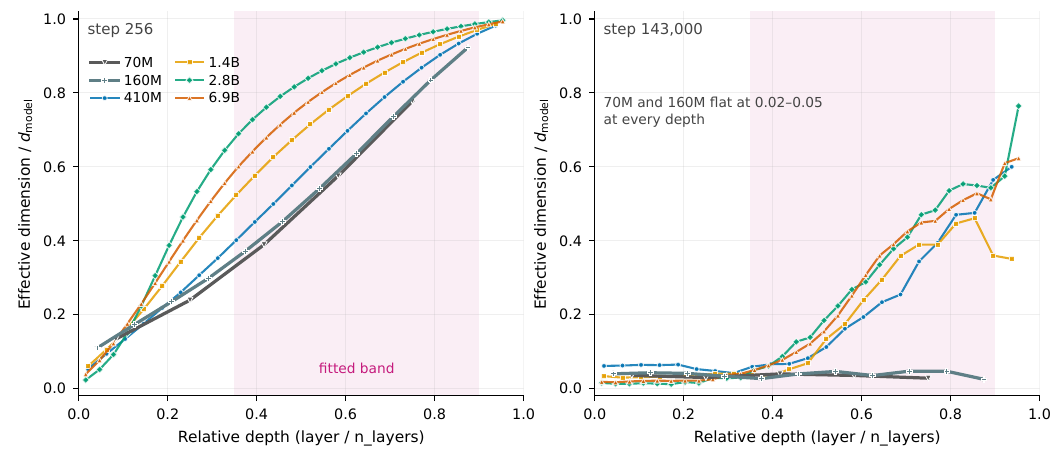}
    \caption{\textbf{The band's geometric signature follows model size, not the
    readout.} Effective dimension by relative depth at two checkpoints; the shaded
    region is the workspace band window (depth fractions 0.35--0.90). (a) At step 256
    every model fans out across the band, rising 5.8- to 44-fold from the early layers
    (70M 5.8, 160M 8.4). (b) By step 143{,}000 only the models from 410M up retain the
    profile (9.9- to 51.9-fold); 70M and 160M are flat at 0.02--0.05 at every depth
    (fold-rise 0.78 and 0.62), despite 160M's working readouts in two evaluations
    (Table~\ref{tab:gate-stability}).}
    \label{geometry}
\end{figure}

Figure~\ref{geometry} shows the effective-dimension depth profiles behind the band
contrast of \ref{Band Geometry}, at the first eligible checkpoint and the last. At
step 256 every model shows the profile, including 70M and 160M, whose band-to-early
contrast at that checkpoint (3.12 and 2.93) matches the larger models' range (2.77 to
3.21); by the final checkpoint only the models from 410M up retain it.

The flat small-model profiles are not a layer-count artifact. Subsampling each larger
model to five or eleven evenly spaced layers, matching the small models' recorded
resolution, leaves the fold-rise across depth at step 143{,}000 unchanged: 9.9 (410M),
10.6 (1.4B), 51.9 (2.8B), and 35.6 (6.9B), against 0.78 for 70M and 0.62 for 160M.
Because an evenly spaced subsample retains each model's first and last recorded layers,
this control rules out layer-count artifacts in the endpoint fold-rise rather than
interior-resolution effects.

%%%%%%%%%%%%%%%%%%%%%%%%%%%%%%%%%%%%%%%%%%%%%%%%%%%%%%%%%%%%

\newpage

\end{document}